\documentclass[11pt]{article}

\usepackage[T1]{fontenc}
\usepackage[utf8]{inputenc}
\usepackage[letterpaper,margin=1in]{geometry}
\usepackage{lmodern}
\usepackage{microtype}
\usepackage{amsthm}
\usepackage[authoryear,round]{natbib}
\usepackage[hidelinks]{hyperref}
\hypersetup{
  pdftitle={On the Statistical Convergence of Discrete Diffusion Models},
  pdfauthor={Yunchen Li, Rui Qiu, Zhou Yu}
}

\newtheorem{theorem}{Theorem}
\newtheorem{lemma}[theorem]{Lemma}
\newtheorem{proposition}[theorem]{Proposition}

\theoremstyle{definition}

\theoremstyle{remark}

\theoremstyle{plain}
\newenvironment{keywords}
  {\par\smallskip\noindent\small\textbf{Keywords:}\ }
  {\par\medskip}

\usepackage{amsmath}
\usepackage{booktabs}
\usepackage{tabularx}
\usepackage{amssymb}

\newtheorem{assumption}{Assumption}

\newcommand{\KL}{\mathrm{KL}}
\newcommand{\TV}{\mathrm{TV}}

\newcommand{\softrelu}{\mathrm{Relu}_{\mathrm{sm}}}
\usepackage{xcolor}

\usepackage{graphicx} 
\usepackage{subcaption}
\usepackage{pifont}
\renewcommand{\t}{^{\top}}

\title{On the Statistical Convergence of Discrete Diffusion Models}
\author{%
  Yunchen Li \quad Rui Qiu \quad Zhou Yu\\[0.6em]
  {\small School of Statistics, KLATASDS-MOE}\\
  {\small East China Normal University}\\
  {\small Shanghai 200062, China}\\[0.4em]
  {\small\texttt{52284404001@stu.ecnu.edu.cn}}\\
  {\small\texttt{rqiu@sfs.ecnu.edu.cn} \quad \texttt{zyu@stat.ecnu.edu.cn}}%
}
\date{}

\begin{document}
\maketitle

\begin{abstract}

We study the statistical convergence of discrete diffusion models in a unified continuous-time framework based on the master equation. Within this framework, we decompose the overall generation error into terminal discrepancy, truncation error, factorization error, estimation error, and discretization error. Our analysis leads to two main conclusions. First, we show that exact coordinate-wise posteriors suffice to generate the prescribed factorized path. The factorization error thus vanishes at every truncation time, and the resulting flow converges to the target distribution. Second, for a fixed finite state space, we derive a non-asymptotic bound on the expected total variation error of order $n^{-1/2}$ up to a logarithmic factor. The analysis allows dependence among the data coordinates. The near-parametric convergence rate also provides partial theoretical support for the favorable scaling behavior observed in practice. We further relate our framework to several existing classes of discrete generative models, including transition-matrix-based, score-based, and flow-based methods. Numerical experiments on synthetic data support the theoretical findings.

\end{abstract}


\section{Introduction}
Diffusion models \citep{ho2020denoising,songscore,lipman2022flow,fukumizu2025flow} have become one of the dominant paradigms in modern generative modeling. By progressively corrupting data and learning reverse denoising dynamics, they provide a flexible mechanism for approximating complex probability distributions. Applications range from image synthesis \citep{peebles2023scalable,yurepresentation} and video synthesis \citep{ho2022video,bar2024lumiere} to generative modeling on Riemannian manifolds \citep{de2022riemannian,yim2023se,li2024spd,huang2026provably}. More recently, discrete diffusion has emerged as a generative framework for large language models. LLaDA and Dream 7B, for example, generate text by iteratively predicting masked tokens from the surrounding context \citep{nielarge,ye2025dream,wan2026dflow,ouyang2026training}.

Early work, such as D3PM \citep{austin2021structured}, extended denoising diffusion to finite state spaces through structured transition matrices. Subsequent studies \citep{sahoo2024simple,shi2024simplified} developed simplified masking-based variants. 
A related line of work models discrete diffusion in continuous time through transition rate matrices and the corresponding master equation \citep{campbell2022continuous}.
This continuous-time viewpoint underlies both formulations based on concatenated scores \citep{sunscore,lou2024discrete,zhangtarget} and discrete flow methods \citep{campbell2024generative,gat2024discrete,vongeneralized}.
These models typically predict each coordinate from the full noisy sequence. A central statistical question is how accurately the resulting sampler can recover the joint data distribution from a finite training sample.

Many theoretical analyses of discrete diffusion models focus on discretization error in the sampling process \citep{chen2024convergence,zhangconvergence,conforti2025non,huang2026epsilon,liang2025absorb,liang2026sharp,dmitriev2026efficient}.
These works typically assume a prescribed bound on the discrepancy between the exact and learned reverse dynamics and study how this error affects the generated distribution, without deriving its dependence on the training sample size.
Statistical analyses have also been developed under regularity or structural assumptions on the oracle dynamics, including temporal smoothness and H\"older extensions to continuous domains \citep{su2025theoretical,wan2025error}.
These analyses yield convergence rates that depend on smoothness or model dimensions. By exploiting the finite state space directly, we obtain a near-parametric convergence rate for fixed vocabulary size and sequence length, while allowing dependence among the data coordinates.
Table~\ref{tab:compare} compares the assumptions and convergence rates of this work with those of prior studies.

A separate question concerns the origin of factorization error.
In finite-step samplers such as D3PM \citep{austin2021structured}, reverse transitions are often constructed using coordinate-wise posterior approximations, which can discard conditional dependence.
A line of recent work has therefore sought to characterize or mitigate this error \citep{yooredi,liudiscrete,lavenant2025error,campbell2025self,xuenergy,chen2025optimal}.
For the coordinate-wise interpolation studied here, we show that exact coordinate-wise endpoint posteriors conditioned on the full noisy sequence generate the prescribed probability path at every time before the endpoint.
Although this path generally differs from the unfactorized endpoint interpolation at intermediate times, both paths have the same target endpoint.
Thus, the factorization term in our continuous-time error decomposition is exactly zero at every truncation time, and the population flow converges to the target distribution.
Implementing these dynamics in discrete time introduces discretization error, which we analyze separately.

\begin{table*}[t]
	\centering
	\scriptsize
	\setlength{\tabcolsep}{3pt}
	\renewcommand{\arraystretch}{1.15}
	\caption{Comparison of theoretical analyses of discrete diffusion models.
		\textbf{Fact.}, \textbf{Estim.}, and \textbf{Disc.} denote factorization error (in our decomposition), estimation error, and discretization error.
		The first row groups the discretization analyses cited above.
		Symbols: \ding{51}, explicitly analyzed; \ding{55}, not analyzed; ---, not applicable.}
	\label{tab:theory_comparison}
	\begin{tabularx}{\textwidth}{
			l
			>{\raggedright\arraybackslash\hsize=1.3\hsize}X
			ccc
			>{\raggedright\arraybackslash\hsize=0.7\hsize}X
		}
		\toprule
		\textbf{Paper} & \textbf{Key assumptions} & \textbf{Fact.} & \textbf{Estim.} & \textbf{Disc.} & \textbf{Convergence rate} \\
		\midrule
		Discretization analyses
		& Prescribed bound on score or rate estimation error.
		& \ding{55} & \ding{55} & \ding{51}
		& --- \\

		\cite{su2025theoretical}
		& Velocity is H\"older in time; product representation for the factorized bound.
		& \ding{55} & \ding{51} & \ding{55}
		& $(\log n/n)^{\frac{1}{9Sd_0}}$ \\

		\cite{wan2025error}
		& H\"older extension of oracle rates; positive lower bound on single-coordinate jump rates.
		& \ding{55} & \ding{51} & ---
		& $\widetilde O\!\left(n^{-\frac{\beta}{6\beta+2d+2}}\right)$ \\

		This work
		& Target probabilities bounded away from zero; fitted posteriors Lipschitz in time.
		& \ding{51} & \ding{51} & \ding{51}
		& $n^{-\frac{1}{2}}(\log n)^{\frac{11}{2}}$ \\
		\bottomrule
	\end{tabularx}
	\par\smallskip
	\begin{minipage}{\textwidth}\raggedright
		Rates describe expected total variation error for fixed vocabulary size $S$ and sequence length $d$; assumptions and estimator classes differ. In \citet{su2025theoretical}, $d_0$ is the fixed Transformer feature dimension. For \citet[v3, Theorem~7]{wan2025error}, we balance estimation and early stopping errors; their uniformization sampler is exact in time. Here $\beta$ is the H\"older exponent, and $\widetilde O$ omits logarithmic factors.
	\end{minipage}
	\label{tab:compare}
\end{table*}

We develop a master-equation framework that connects coordinate-wise posterior estimation to the error of the resulting continuous-time flow and its Euler discretization.
We measure generation error by the total variation (TV) distance between the generated and target distributions and bound it by the sum of five terms: terminal discrepancy, truncation error, factorization error, estimation error, and discretization error.
This decomposition allows us to analyze posterior factorization and neural network estimation separately. Unlike discretization analyses that assume a prescribed estimation accuracy, we derive finite-sample bounds on neural posterior estimation error and its contribution to generation error.

Within this framework, the continuous-time dynamics driven by exact coordinate-wise posteriors reproduce the prescribed coordinate-wise interpolation path.
For a fixed finite state space, we establish a non-asymptotic bound on the expected TV error with near-parametric dependence on sample size.
The bound holds for softmax-ReLU empirical risk minimizers under the stated positivity and temporal regularity assumptions, with suitable choices of network size, truncation time, and Euler step size.
We further demonstrate the generality of our formulation by establishing explicit connections to transition-matrix-based, score-based, and flow-based methods.
Several existing models can thus be viewed as instantiations or variants of a common framework.
These connections extend our error decomposition and convergence guarantees to equivalent formulations, while the proof strategy can be adapted to related models.
Our main contributions are summarized as follows.
\begin{enumerate}
	\setlength{\itemsep}{1pt}
	\setlength{\parskip}{0pt}
	\item We present a unified master-equation framework for discrete diffusion models and clarify its connections to existing discrete flow methods.
	
	\item We show that exact coordinate-wise posteriors realize the prescribed interpolation path at every time before the endpoint, eliminating the population factorization error.
	
	\item We establish a non-asymptotic bound of $O\left(\log^{11/2}(n)/\sqrt{n}\right)$ on the expected generation error under mild assumptions, allowing dependence among the data coordinates.
\end{enumerate}

\section{Discrete Flow Formulation}
\subsection{Setting and Notation}

We consider a $d$-dimensional discrete random variable $X=(X^1,\dots,X^d)^\top$ taking values in $\mathcal{V}^d$, where $\mathcal{V}=\{1,\dots,S\}$ and $S$ denotes the vocabulary size. For a vector $X$, we write $X^i$ for its $i$-th coordinate and $X^{-i}$ for the vector obtained by removing the $i$-th coordinate. Throughout the paper, uppercase letters such as $X$, $X_t$ and $\widetilde{X}_t$ denote random vectors, while lowercase letters such as $x$, $x_t$, $\widetilde{x}_t$
denote their realizations or fixed states. In particular, $X_t$ and $\widetilde{X}_t$ have marginal distributions $P_t$ and $Q_t$, respectively.

We write $\delta(a,b)$ for the Kronecker delta, namely, $\delta(a,b)=1$ if $a=b$, and $\delta(a,b)=0$ otherwise. The same notation applies to vector states. Let $\Delta_{s-1}:=\bigl\{p\in[0,\infty)^s:\sum_{j=1}^s p_j=1\bigr\}$ denote the simplex of probability distributions on $s$ elements. For probability measures $\mu$ and $\nu$, $\KL(\mu,\nu)$ denotes the Kullback--Leibler divergence, and $\TV(\mu,\nu)$ denotes the total variation distance. For a matrix $A$, we write { $\|A\|_{1\to 1}:=\sup_{x\neq 0}\|Ax\|_1/\|x\|_1$} for the induced $\ell_1$ operator norm, and $A\t $ for its transpose. We use $I$ to denote the identity matrix of appropriate dimension and $\otimes$ to denote the tensor product. The notation $a_n=O(b_n)$ or $a_n\lesssim b_n$ means that there exists a constant $C>0$ such that $|a_n|\le C|b_n|$ for all sufficiently large $n$. For $a\in\{1,\ldots,m\}$, let $e_m(a)$ denote the $m$-dimensional one-hot vector with a $1$ in position $a$. For a state $x\in\mathcal V^d$, write $e(x):=\bigotimes_{i=1}^d e_S(x^i)\in\mathbb R^{S^d}$. We omit the dimension subscript when it is clear from context. Unless otherwise specified, $P$ denotes a probability distribution.

\subsection{Probability Flow and the Master Equation}

Let $P_1$ be the target data distribution and $P_0$ be a tractable reference distribution. For $t\in[0,1]$, we define the mixture path
\begin{equation}
    P_t := \alpha(t) P_0 + \big(1-\alpha(t)\big) P_1 ,
    \label{eq:flow}
\end{equation}
where $\alpha:[0,1]\to[0,1]$ is continuous, continuously differentiable on $[0,1)$, and satisfies $\alpha(0)=1$, $\alpha(1)=0$, $\alpha(t)>0$, and $\alpha'(t)\le0$ for $t<1$. Fix a joint distribution $P(X_0,X_1)$ with marginals $P_0$ and $P_1$, and define the conditional path by
\[
P_t(x\mid X_0,X_1):=\alpha(t)\delta(x,X_0)+(1-\alpha(t))\delta(x,X_1).
\]
Its marginal is given by \eqref{eq:flow}. Transition rate formulas below are understood for $0\le t<1$.

On the discrete state space $\mathcal{V}^d$, the continuous-time evolution of the distribution is governed by the master equation
\begin{equation}
\begin{aligned}
    \partial_t P_t(x)
    &= \sum_{j\neq x} R_t^*(x,j) P_t(j)
    - \sum_{j\neq x} R_t^*(j,x) P_t(x) \\
    &= (R_t^* P_t)(x),
\end{aligned}
\label{master equation}
\end{equation}
where $R_t^*$ is the $S^d\times S^d$ transition rate matrix, and $R_t^*(i,j)$ denotes the jump rate from state $j$ to state $i$. Its off-diagonal entries are nonnegative, and its column sums are all zero. Our goal is to characterize the transition rate matrix $R_t^*$ inducing the probability flow defined above. The following proposition gives a conditional expectation representation of $R_t^*$. Its statement and proof are similar to those of Proposition 3.1 in \cite{campbell2024generative}.

\begin{proposition}
\label{oracle R}
For any $t\in[0,1)$ and state $x\in\mathcal V^d$ with $P_t(x)>0$, the transition rate can be chosen as
\begin{equation*}
    R_t^*(\cdot,x)=\mathbb{E}_{P(X_0,X_1 \mid X_t=x)}\big[R_t^*(\cdot,x \mid X_0,X_1)\big],
\end{equation*}
where $R_t^*(\cdot,\cdot \mid X_0, X_1)$ denotes the conditional transition rate matrix associated with the conditional distribution $P_t(\cdot\mid X_0, X_1)$.
\end{proposition}

The following lemma provides an explicit construction of this conditional transition rate.

\begin{lemma}
\label{condition_Rt_solution}
For distinct endpoints $X_0\ne X_1$ and any $b\ge0$, the off-diagonal entries of $R_t^*(\cdot,\cdot\mid X_0,X_1)$ can be chosen as
\begin{equation}
\label{eq:condition_R_star}
    R_t^*(i, j \mid X_0, X_1) = 
    \begin{cases} 
        b, & i=X_0, j=X_1, \\
        \dfrac{b(1-\alpha(t)) - \alpha'(t)}{\alpha(t)}, & i=X_1, j=X_0, \\
        0, & \text{otherwise}. 
    \end{cases}
\end{equation}
The diagonal entries are defined by
\[
R_t^*(i, i \mid X_0, X_1) = - \sum_{j \neq i} R_t^*(j, i \mid X_0, X_1).
\]
If $X_0=X_1$, we take the conditional rate matrix to be zero.
\end{lemma}

The generator \eqref{eq:condition_R_star} is not unique: different choices of $b$ yield the same marginal path. We take $b=0$, which permits jumps only from $X_0$ to $X_1$ when the endpoints are distinct, at rate
\[
R_t^*(X_1,X_0\mid X_0,X_1)= -\frac{\alpha'(t)}{\alpha(t)}{.}
\]
We use the linear schedule $\alpha(t)=1-t$ below; other schedules are discussed in Section~\ref{general case}. For distinct endpoints, the conditional rate matrix is then
\begin{equation*}
\begin{aligned}
   R_t^*(i,j \mid X_0,X_1)=
    \begin{cases}
        \dfrac{1}{1-t},& i=X_1,\ j=X_0, \\[6pt]
        \dfrac{-1}{1-t}, &i=j=X_0,\\
        0,& \text{otherwise}.
    \end{cases}
\end{aligned}
\end{equation*}
Combining this construction with Proposition~\ref{oracle R} yields the oracle transition rate matrix $R_t^*$.

\subsection{Posterior Estimation and Factorization}

The reference distribution $P_0$ is known, whereas $P_1$ is available only through samples. The posterior expectation in Proposition~\ref{oracle R} therefore cannot be evaluated directly. We consider the population loss
\begin{equation*}
    L_t(R)=
    \mathbb{E}_{P(X_0,X_1)P_t(X_t\mid X_0,X_1)}
    \bigl\|
        R(\cdot,X_t)-R_t^*(\cdot,X_t\mid X_0,X_1)
    \bigr\|^2,
\end{equation*}
using the conditional path above with $\alpha(t)=1-t$.
It follows that $R_t^*\in\arg\min_R L_t(R)$. The conditional rates contain the factor $1/(1-t)$, which becomes singular as $t \to 1$. Under $\alpha(t)=1-t$ and $b=0$, averaging the conditional generator according to Proposition~\ref{oracle R} gives, for any state $x$ with $P_t(x)>0$,
\begin{equation}
    R_t^*(\cdot,x)=\frac{1}{1-t}\left(P(X_1=\cdot\mid X_t=x)-e(x)\right).
    \label{eq:transition rate2}
\end{equation}
Since $1/(1-t)$ and $e(x)$ are known, estimating the oracle transition rate $R_t^*$ is equivalent to estimating the full endpoint posterior
\[
U_t^*(\cdot\mid x) :=P(X_1=\cdot\mid X_t=x).
\]
To estimate this posterior, we consider the cross-entropy loss
\[
L_t(U)=\mathbb{E}_{P(X_0,X_1)P_t(X_t\mid X_0,X_1)}\mathrm{KL}\left(e(X_1), U(\cdot\mid X_t)\right),
\]
whose minimizer is $U_{t}^*$.

However, learning the full posterior through $L_t(U)$ requires predicting probabilities over $S^d$ states for each input, which becomes computationally prohibitive as $d$ grows. We therefore estimate coordinate-wise endpoint posteriors along a new interpolation path $Q_t$. For $i=1,\dots,d$, let $W:\mathcal{V}^d\times[0,1]\times\{1,\dots,d\}\rightarrow \Delta_{S-1}$ be a function that predicts the endpoint coordinate $X_1^i$ from the full intermediate state. We define the coordinate-wise loss
\begin{equation}
    L_t^i(W)=\mathbb{E}_{P(X_0,X_1)Q_t(\widetilde{X}_t\mid X_0,X_1)} \KL\Big(e(X_1^i),W(\widetilde{X}_t,t,i)\Big),
    \label{eq:loss_q}
\end{equation}
where the conditional distribution is defined by
\begin{equation}
    Q_t(\widetilde{X}_t\mid X_0,X_1):=\prod_{i=1}^d   \Bigl((1-t)\delta(\widetilde{X}_t^i,X_0^i)+t\delta(\widetilde{X}_t^i,X_1^i)\Bigr).
    \label{eq:flow_q}
\end{equation}
Correspondingly, we define the factorized probability flow as
\begin{equation}
    Q_t(x) := \sum_{X_0,X_1} P(X_0,X_1) Q_t(x\mid X_0,X_1).
    \label{eq:Q_t}
\end{equation}
The product structure in \eqref{eq:flow_q} is conditional on the endpoints and does not assume independent data coordinates. In general, $Q_t$ differs from $P_t$ at intermediate times, but both paths have endpoints $P_0$ and $P_1$. Let $\mathcal D=\{(x_{0,m},x_{1,m})\}_{m=1}^n$ consist of independent endpoint pairs. For each fixed $t$, draw the intermediate states conditionally independently across samples:
\[
x_{0,m},x_{1,m})\sim P(X_0,X_1),
\qquad
\widetilde x_{t,m}\sim Q_t(\cdot\mid x_{0,m},x_{1,m}),
\qquad m=1,\dots,n.
\]
Here and below, expectations over the training data include this auxiliary interpolation randomness.
Then the empirical loss based on $n$ i.i.d.\ samples is defined as
\begin{equation}
    L_{t,n}^i(W)
    =
    \frac{1}{n}\sum_{m=1}^n
    \KL\Bigl(
        e(x_{1,m}^i),\, W(\widetilde x_{t,m},t,i)
    \Bigr).
    \label{eq:sample level loss}
\end{equation}

For each fixed $(t,i)$ with $t<1$, we select population and empirical minimizers:
\[
\widetilde{W}\in \arg\min_W L_t^i (W),
\qquad
\widehat{W}{\in}\arg\min_{W\in\mathcal{F}} {L_{t,n}^i}(W),
\]
where the population minimization is over all measurable probability predictors and $\mathcal F$ is the optimization class for the empirical estimator. We use $\widetilde W(x,t,i)$ and $\widehat W(x,t,i)$ to denote the corresponding families of posterior predictors. We take the empirical family to be jointly measurable in the training randomness and $t$. For the bounded-parameter network class considered below, an empirical minimizer exists for each fixed $(t,i)$ by compactness of the parameter set and continuity of the empirical loss. The population minimizer admits the closed-form expression 
\[
\widetilde{W}(x,t,i)= 
\mathbb{E}_{P(X_0, X_1 \mid \widetilde{X}_t=x)} \big[e(X_1^i)\big] = P\big(X_1^i=\cdot\mid\widetilde{X}_t=x\big).
\]
Similar to \eqref{eq:transition rate2}, the vector
\[
\frac{1}{1-t}\left(\widetilde{W}(x,t,i)-e(x^i)\right)
\]
can be interpreted as the coordinate-wise transition rate associated with the $i$th coordinate. The empirical estimator $\widehat{W}(x,t,i)$ induces the corresponding empirical coordinate-wise transition rate in the same way.
\subsection{Generation Process}

For $0\le t<1$, a transition rate matrix $R_t$ defines the continuous-time generation dynamics
\begin{equation}
    \partial_t P_t = R_t P_t .
    \label{generation method}
\end{equation}
We consider the oracle, population, and empirical flows, together with an Euler approximation of the empirical flow. All four evolutions start from $P_0$. First, let $P_t$ denote the distribution generated by the oracle transition rate $R_t^*$. By construction, this is the probability path in \eqref{eq:flow}. Next, let $\widetilde{P}_t$ denote the distribution generated by the population transition rate matrix $\widetilde{R}_t$, where
\begin{equation}
\begin{aligned}
\widetilde R_t(\cdot,x)
&=\frac{1}{1-t}\sum_{i=1}^d\Bigl(e(x^1)\otimes\cdots\otimes e(x^{i-1})\\
&\qquad\otimes\bigl(\widetilde W(x,t,i)-e(x^i)\bigr)\otimes e(x^{i+1})\otimes\cdots\otimes e(x^d)\Bigr).
\end{aligned}
  \label{eq:widetilde_R}
\end{equation}
Each summand specifies jumps that change the $i$th coordinate while leaving the others fixed. The rates depend on the full current state through $\widetilde W(x,t,i)$, allowing the dynamics to capture dependence among coordinates. Summing over $i$ yields a Markov generator on the joint state space $\mathcal V^d$.

Similarly, let $\widehat{P}_t$ denote the distribution generated by the empirical estimator $\widehat{R}_t$, with
\begin{equation}
\begin{aligned}
\widehat R_t(\cdot,x)
&=\frac{1}{1-t}\sum_{i=1}^d\Bigl(e(x^1)\otimes\cdots\otimes e(x^{i-1})\\
&\qquad\otimes\bigl(\widehat W(x,t,i)-e(x^i)\bigr)\otimes e(x^{i+1})\otimes\cdots\otimes e(x^d)\Bigr).
\end{aligned}
    \label{eq:widehat_R}
\end{equation}

In addition, we consider $\widehat{P}_t^h$, the distribution induced by the empirical estimator $\widehat{R}_t$ under the explicit Euler discretization. Let $T\in(0,1)$, choose a positive integer $M$, and set $h=T/M$ and $t_k=kh$ for $k=0,\ldots,M$. Starting from $\widehat P_0^h=P_0$, the updates for $k=0,\ldots,M-1$ are
\begin{equation}
    \widehat{P}_{t_{k+1}}^h = (I + h \widehat{R}_{t_k}) \widehat{P}_{t_k}^h.
    \label{eq:euler}
\end{equation}
We take $h\le(1-T)/d$ so that each update is a probability vector, as shown in Lemma~\ref{discretization error}. Related time discretizations are used in existing methods \citep{sunscore,campbell2024generative,nie2025large}.

The framework allows general reference distributions; applications commonly use uniform or mask initializations. Our main analysis uses a uniform $P_0$. The statistical analysis in Section~3.2 additionally assumes the independent endpoint coupling $P(X_0,X_1)=P_0(X_0)P_1(X_1)$. Other reference distributions are discussed in Section~\ref{general case}.

\subsection{Relation to Existing Discrete Flow Methods}

Several formulations of discrete flow matching have been developed \citep{gat2024discrete,vongeneralized,campbell2024generative}. We discuss how our framework relates to these approaches.

\citet{campbell2024generative} specify the intermediate distribution through the conditional path $P_t(X_t\mid X_1)$, with uniform and mask initializations as examples. Our formulations in \eqref{eq:flow} and \eqref{eq:flow_q} instead describe the interpolation directly in terms of its endpoints, following the path-based construction of continuous flow matching \citep{lipman2022flow}. Keeping $P_0$ and the interpolation rule explicit allows different reference distributions to be considered within the same construction. It also makes clear how the reference distribution enters both the probability path and the posterior prediction task.

The interpolation schemes in \citet{gat2024discrete} and \citet{vongeneralized} are closely related to the coordinate-wise path in \eqref{eq:flow_q}. Our formulation, however, emphasizes the master-equation description of the evolving joint distribution. This makes explicit how coordinate-wise posterior predictions determine the joint transition rates, providing a direct link between learning and generation. In addition, the loss in \eqref{eq:loss_q} directly expresses the endpoint-prediction task used to train neural denoisers, keeping the formulation closely connected to practical training.

Overall, the framework builds on existing discrete flow methods \citep{gat2024discrete,vongeneralized,campbell2024generative} and the related discrete diffusion approaches discussed in Section~\ref{sec:connect with other methods}. The value of the master-equation perspective is that the probability path, posterior learning, and generation dynamics can be examined within one formulation. This allows the role of each component and the assumptions it requires to be stated clearly, providing a consistent starting point for the theoretical analysis that follows.

\section{Theoretical Results}
\subsection{Error Decomposition and the Role of Factorization}
In this section, we analyze the generation error of discrete diffusion models under the proposed framework. Our goal is to understand how different sources of error contribute to the final generated distribution.

The generator formulas contain the factor $1/(1-t)$, which is singular at $t=1$. We therefore stop generation at a truncation time $T<1$.
We study the distance between the generated distribution $\widehat{P}_T^h$ and the target distribution $P_1$. The following lemma decomposes the total generation error into several interpretable terms arising along the full training and sampling pipeline.

\begin{lemma}
\label{upper and lower bound}
For any $T\in(0,1)$, the TV distance between $P_1$ and $\widehat{P}_T^h$ satisfies the following upper bound:
\begin{equation*}
\begin{aligned}
\TV(P_1,\widehat{P}^h_{T}) \le\;& \underbrace{\TV(P_1,Q_{1})}_{\text{Terminal discrepancy}} + \underbrace{\TV(Q_1,Q_{T})}_{\text{Truncation error}} + \underbrace{\TV(Q_{T},\widetilde{P}_{T})}_{\text{Factorization error}} \\&+ \underbrace{\TV(\widetilde{P}_T,\widehat{P}_T)}_{\text{Estimation error}} + \underbrace{\TV(\widehat{P}_{T},\widehat{P}^h_{T})}_{\text{Discretization error}} .
\end{aligned}
\end{equation*}
\end{lemma}

This lemma follows directly from the triangle inequality. We first consider the terminal discrepancy $\TV(P_1,Q_1)$. Although $P_t$ and $Q_t$ are generally different for intermediate times, they share the same endpoint. Recall that
\[Q_t(\widetilde X_t\mid X_0,X_1)=\prod_{i=1}^d\left((1-t)\delta(\widetilde X_t^i,X_0^i)+t\delta(\widetilde X_t^i,X_1^i)
\right).
\]
At $t=1$, every coordinate comes from the same target sample $X_1$, so
\[
Q_1(\widetilde X_1\mid X_0,X_1)=\prod_{i=1}^d \delta(\widetilde X_1^i,X_1^i)=\delta(\widetilde X_1,X_1).
\]
Thus, marginalizing over $(X_0,X_1)$ yields
\[
Q_1(x)=\sum_{X_0,X_1}P(X_0,X_1)\delta(x,X_1)=P_1(x).
\]
Hence the terminal discrepancy vanishes:
\[
\TV(P_1, Q_1) = 0.
\]

We next bound the truncation error $\TV(Q_1,Q_T)$ caused by stopping at $T<1$.

\begin{lemma}
\label{time_trunc}
For any $T\in(0,1)$, the truncation error satisfies
\begin{equation*}
\TV(Q_1,Q_T)\le 1-T^d.
\end{equation*}
\end{lemma}

We now turn to the factorization error $\TV(Q_T,\widetilde P_T)$, which measures how closely the continuous-time dynamics driven by the exact coordinate-wise posteriors reproduce the prescribed path $Q_t$ at time $T$.

\begin{theorem}
For any $t \in [0,1)$, the distribution $\widetilde{P}_t$ generated according to \eqref{eq:widetilde_R} coincides with $Q_t$ defined in \eqref{eq:Q_t}, that is,
\[
\widetilde{P}_t = Q_t.
\]
Consequently, the factorized population generator exactly realizes the coordinate-wise interpolation path $Q_t$.
\label{generation result of widetilde P}
\end{theorem}

This result clarifies the role of factorization in the generation process. Estimating the full conditional distribution \(P(X_1 \mid X_t)\) induces the flow \(P_t\), whereas estimating the coordinate-wise conditionals \(P(X_1^i \mid \widetilde X_t)\) induces the flow \(Q_t\). In the existing literature, the factorization error is commonly understood as the discrepancy between the original and factorized probability flows, which in our framework corresponds to \(\mathrm{TV}(P_t,\widetilde P_t)\). However, obtaining a meaningful uniform upper bound on this discrepancy is difficult in general. More importantly, controlling this discrepancy is unnecessary for our purpose, since the ultimate goal of generative modeling is to approximate the target distribution at the terminal time rather than to match the entire intermediate probability path. This observation motivates the error decomposition in Lemma~\ref{upper and lower bound}, where we instead define the factorization error as \(\mathrm{TV}(Q_T,\widetilde P_T)\). By Theorem~\ref{generation result of widetilde P}, this term vanishes identically, since the factorized population generator exactly realizes the factorized probability path. Although \(P_t\) and \(Q_t\) generally differ at intermediate times, they share the target endpoint \(P_1=Q_1\). Hence, at any truncation time \(T\in(0,1)\), the discrepancy between \(\widetilde P_T\) and \(P_1\) is precisely the truncation error. Lemma~\ref{time_trunc} gives
\[
\TV(\widetilde P_T,P_1)=\TV(Q_T,Q_1)\le 1-T^d.
\]
Thus, the factorized population flow converges to the target distribution in total variation as $T \to 1$.

\subsection{Estimation and Discretization Errors}

We now analyze $\TV(\widetilde P_T,\widehat P_T)$, which corresponds to the estimation error. Following \cite{bos2022convergence}, we use the truncated KL divergence with the fixed threshold $B=2$:
\[
\KL_2(p,q):=\sum_{j=1}^S p_j\min\!\left\{2,\log\frac{p_j}{q_j}\right\},
\qquad p,q\in\Delta_{S-1},
\]
with the usual limiting conventions at zero probabilities. We write $\mathbb E_{Q_s}$ for expectation over $X\sim Q_s$. The following lemma bounds this estimation error in terms of the truncated KL risk of the posterior estimator.

\begin{lemma}
\label{Kolmogorov decomposition}
For every $t\in[0,1)$, the distributions generated according to \eqref{eq:widetilde_R} and~\eqref{eq:widehat_R} satisfy
\begin{equation*}
\TV(\widetilde P_t,\widehat P_t)
\le\int_0^t\sum_{i=1}^d\frac1{1-s}
\left\{\mathbb E_{Q_s}
\KL_2 \bigl(\widetilde W(X,s,i),\widehat W(X,s,i)\bigr)
\right\}^{1/2}ds.
\end{equation*}
\end{lemma}
Training still minimizes the empirical cross-entropy loss in \eqref{eq:sample level loss}; the logarithmic truncation is used only to measure prediction risk. Theorem 3.5 in \cite{bos2022convergence} then yields the following statistical and approximation error decomposition.
\begin{lemma}
\label{lem:error_decomposition}
For $n\ge3$, any $t\in[0,1)$, and $i=1,\ldots,d$, the expected truncated KL risk satisfies
\begin{equation*}
\begin{split}
&\mathbb E_{\mathcal D}\mathbb E_{Q_t}
\KL_2\bigl(\widetilde W(X,t,i),\widehat W(X,t,i)\bigr)\lesssim
\frac{\log\mathcal N_n(\mathcal F)+S\log n}{n}
+\inf_{f\in\mathcal F}\bigl[L_t^i(f)-L_t^i(\widetilde W)\bigr],
\end{split}
\end{equation*}
where $\mathcal N_n(\mathcal F)$ is defined in Definition~\ref{def:covering}.
\end{lemma}

To control the approximation term, we impose a lower-bound assumption on the target distribution $P_1$.
\begin{assumption}
\label{assumption:probability bound}
There exists a constant $c_1 > 0$ such that the probability distribution $P_1$ is bounded below, i.e.,
\[
P_1(x) \ge c_1, \quad \forall x \in \mathcal{V}^d.
\]
\end{assumption}

Assumption~\ref{assumption:probability bound} is a full-support condition on $\mathcal V^d$. It provides the probability lower bounds used to approximate the endpoint posterior directly on the discrete state space, without requiring a smooth extension to a continuous domain. A similar assumption is also used in the analysis of continuous diffusion models \citep{oko2023diffusion}. For the statistical analysis, we take the optimization class $\mathcal{F}$ to be the $\softrelu$ network class introduced in Definition~\ref{def:softmax-relu}. This is a standard ReLU neural network with a softmax layer appended to the final layer. We write $\softrelu(\mathcal{L},\mathcal{W},\mathcal{S})$ for networks with depth $\mathcal{L}$, width $\mathcal{W}$, and size $\mathcal{S}$. The class $\mathcal F=\mathcal F_n$ may depend on $n$ through its architecture; we suppress this dependence in the notation. The weights and biases are bounded in absolute value by a fixed constant independent of $n$. 
Implicit constants in the statistical bounds may depend on $c_1$ and the fixed parameter bound, but are independent of $n$ and $t$.

\begin{lemma}
Assume Assumption~\ref{assumption:probability bound} holds. For  sufficiently large $n$ and any $t\in[0,1)$ and $i=1,\dots,d$, there exists a neural network $f\in \softrelu(\mathcal{L},\mathcal{W},\mathcal{S})$ with $\mathcal{L}=O(\log n \, \log(2d)+\log^2 n)$ and $\mathcal{W}=O(S^{d}d^2 +S\log^2 n)$ such that
\begin{equation*}
L_t^i(f)-L_t^i(\widetilde W)
\lesssim\frac{1}{1-t}S^{d-1}\frac{1}{n^2}.
\end{equation*}
\label{approximation error}
\end{lemma}

Lemma~\ref{approximation error} shows that, for fixed $S$, $d$, and $t\in[0,1)$, a neural network can approximate the posterior $\widetilde W(x,t,i)$ with an error of $O(n^{-2})$ while its depth and width grow only polylogarithmically in $n$. The key is that $x$ takes values only in the finite space $\mathcal V^d$, rather than a continuous state space. At each fixed time, the network therefore only needs to approximate a finite collection of posterior values, much like a lookup table. The construction approximates the logarithm of each numerator in the posterior formula and combines the resulting outputs using softmax. Combining this approximation bound with the statistical error decomposition in Lemma~\ref{lem:error_decomposition} yields the following truncated KL risk bound.

\begin{theorem}
Assume Assumption~\ref{assumption:probability bound} holds, and fix $t\in[0,1)$ and $i\in\{1,\dots,d\}$. For sufficiently large $n\ge 3$, suppose that $\softrelu(\mathcal L,\mathcal W,\mathcal S)$ contains an approximating network from Lemma~\ref{approximation error}, where $\mathcal L=O(\log n\,\log(2d)+\log^2 n)$ and $\mathcal W=O(S^dd^2+S\log^2 n)$. Then the expected truncated KL risk satisfies
\begin{equation*}
\begin{split}
&\mathbb E_{\mathcal D}\mathbb E_{Q_t}
\KL_2\bigl(\widetilde W(X,t,i),\widehat W(X,t,i)\bigr)\lesssim
\frac{S^{2d}d^4\log^9n\log^4(2d)\log(2S)}{n}
+\frac{S^{d-1}}{(1-t)n^2}.
\end{split}
\end{equation*}
\label{excess risk}
\end{theorem}

We next bound the discretization error on $[0,T]$. We impose a time-Lipschitz condition on the empirical posterior predictors $\widehat{W}$. This assumption is mild, as ReLU neural networks are generally Lipschitz continuous \citep{huang2022error}.

\begin{assumption}
\label{ass:global_generator}
There exists a constant $L>0$ such that for all $s,t\in[0,T]$,
\[
\sup_{x,i}\Big\|\widehat{W}(x,t,i) - \widehat{W}(x,s,i)\Big\|_{1}\le L |t-s|.
\]
\end{assumption}

Use the uniform mesh $t_k=kh$, $k=0,\ldots,M$, with $h=T/M$, as in \eqref{eq:euler}. The following lemma bounds the discretization error on this mesh.

\begin{lemma}
\label{discretization error}
Assume Assumption~\ref{ass:global_generator} holds and $h\le(1-T)/d$, so that each Euler update is a probability vector. Then, for $k=0,\ldots,M$,
\[
\TV(\widehat P_{t_k}, \widehat P_{t_k}^h)
\le
\frac{L+2+4d}{8(1-T)}
\left(e^{\frac{2d}{1-T}t_k}-1\right)h.
\]
\end{lemma}

For the discretization error, we provide an independent derivation for the posterior-based flow generator in \eqref{eq:widehat_R}, rather than applying existing bounds such as those of \citet{liang2025discrete}. These studies often use different formulations, including concatenated-score-based approaches, whereas our analysis is developed within a flow-based generative framework. Although these formulations are closely related and can be equivalent under suitable conditions (see Section~\ref{sec:connect with other methods}), their differences make existing discretization bounds difficult to apply directly. The resulting bound keeps the dependence on $T$ and the time-Lipschitz constant $L$ explicit. We also note that the bound in Lemma~\ref{discretization error} may not be optimal. Nevertheless, it suffices to establish our overall convergence guarantee; sharpening this bound is not the primary focus of this work.

\subsection{Overall Convergence Guarantee}

Combining Lemmas~\ref{upper and lower bound} and~\ref{time_trunc}, Theorems~\ref{generation result of widetilde P} and~\ref{excess risk}, and Lemma~\ref{discretization error}, we obtain the following overall convergence guarantee with suitable choices of the truncation time and step size.

\begin{theorem}
\label{upper and lower bound formal}
Let $n\ge3$ be sufficiently large. Assume Assumptions~\ref{assumption:probability bound} and \ref{ass:global_generator} hold.
Suppose that $\softrelu(\mathcal L,\mathcal W,\mathcal S)$ contains an approximating network from Lemma~\ref{approximation error}, where $\mathcal L=O(\log n\,\log(2d)+\log^2 n)$ and $\mathcal W=O(S^dd^2+S\log^2 n)$.
Let
\[
T=\Bigl(1-\frac1n\Bigr)^{1/d},
\qquad
h=O\!\left(\frac{1}{d(L+2+4d)\,n^2}e^{-2d^2n}\right).
\]
Choose a sufficiently fine uniform mesh so that $T/h$ is an integer and $h\le(1-T)/d$. Then there exists a constant
\[
C_{S,d}=O\!\left(S^{d}d^{3}\log^{2}(2d)\log^{1/2}(2S)\right)
\]
such that
\[
\mathbb{E}_{\mathcal D} \TV(P_1,\widehat{P}_T^h)
\le
C_{S,d}\frac{\log^{11/2}n}{\sqrt n}.
\]
The implicit constant in the bound on $C_{S,d}$ may depend on $c_1$ and the fixed parameter bound.
\end{theorem}

For fixed $S$ and $d$, the theorem gives an expected generation error bound of order $n^{-1/2}$ up to logarithmic factors. The finite discrete state space allows us to construct accurate neural network approximations of the posterior. In particular, the exponent of $n$ does not depend on $d$, so the bound retains a nearly parametric rate as the sample size increases. The constant and the required network size still depend on $S$ and $d$. Unlike existing sampling convergence analyses \citep{liang2025discrete}, which typically assume an estimation error of order $\epsilon$ and determine the number of sampling steps required to achieve a discretization error of the same order, our analysis provides an end-to-end statistical convergence guarantee that explicitly relates the overall generation error to the training sample size $n$. This result provides partial theoretical support for the favorable scaling with sample size observed in practice.

\section{Generalizations and Connections}

\subsection{Interpolation Schedules, Reference Distributions, and Network Architectures}
\label{general case}
Although our main analysis uses the linear schedule $\alpha(t)=1-t$ for simplicity, the framework also permits other interpolation schedules. The schedule enters the analysis through the nonnegative rate factor $g(t):=-\alpha'(t)/\alpha(t)$ and the truncation error, which depends on $\alpha(T)$. For schedules with $g(t)$ of the same order as $1/(1-t)$ near $t=1$, the arguments in Section~3 can yield the same dependence on sample size with suitable modifications. For example, $\alpha(t)=(1-t)^r$ with a fixed $r>0$ gives $g(t)=r/(1-t)$. More generally, the analysis can be adapted when the terms involving $\alpha(t)$ can be controlled explicitly, with guarantees depending on its behavior near $t=1$.

The framework also allows reference distributions other than the uniform distribution used in our analysis. In particular, the expression for the population minimizer $\widetilde W(x,t,i)=P(X_1^i=\cdot\mid\widetilde X_t=x)$ depends on $P_0$, so the posterior approximation argument in Lemma~\ref{approximation error} must account for this choice. When this posterior has a tractable explicit form, the same proof strategy may be used to derive analogous convergence guarantees. As an example, consider a mask distribution, another common choice of $P_0$. Here, we retain the linear schedule $\alpha(t)=1-t$ and let $P_0$ be concentrated at $(m,\ldots,m)$, where $m\notin\mathcal V$ denotes a mask symbol. The intermediate states then lie in $(\mathcal V\cup\{m\})^d$, while $P_1$ remains supported on $\mathcal V^d$. Under this initialization, the posterior has a ratio representation analogous to that in Lemma~\ref{lem:posterior_representation}: the uniform reference factor
\[
\phi(x,a,t,j)=\frac{1-t}{S}+t\delta(x^j,a),\qquad x\in\mathcal V^d,
\]
is replaced by
\[
\psi(x,a,t,j)=(1-t)\delta(x^j,m)+t\,\delta(x^j,a),\qquad x\in(\mathcal V\cup\{m\})^d.
\]
More precisely, for $a\in\mathcal V$ and any state $x\in(\mathcal V\cup\{m\})^d$ with $Q_t(x)>0$, we have
\[
P(X_1^i=a\mid \widetilde X_t{=x})=\frac{
\psi({x},a,t,i)
\sum_{x_{1}^{-i}} P_1(X_1^i=a,X_{1}^{-i}=x_{1}^{-i})\prod_{j\neq i}\psi({x},x_1^j,t,j)
}{
\sum_{a'}
\psi({x},a',t,i)
\sum_{x_{1}^{-i}} P_1(X_1^i=a',X_{1}^{-i}=x_{1}^{-i})\prod_{j\neq i}\psi({x},x_1^j,t,j)
}.
\]
Here, the sums are over $a'\in\mathcal V$ and $x_1^{-i}\in\mathcal V^{d-1}$. With $\psi$ replacing $\phi$, the posterior retains the same explicit structure as in the uniform case. This provides a basis for adapting the neural network approximation argument in Lemma~\ref{approximation error} to mask initialization.

As for the network architecture, we use softmax-ReLU networks because the approximation and composition bounds needed in our proof are available; the relevant auxiliary results are collected in Appendix~\ref{sec:ancillary}. Together with covering number bounds, these tools allow us to control the estimation error. Transformer architectures are common in discrete diffusion language models. Since our argument exploits the finiteness of the discrete state space, we expect the same perspective to be useful for their analysis as well. Extending our convergence guarantee to these architectures would require corresponding approximation and complexity bounds, together with suitable temporal regularity of the fitted posterior family.

\subsection{Connection with Other Discrete Diffusion Methods}
\label{sec:connect with other methods}

Discrete diffusion methods can be grouped into three main categories: transition-matrix-based methods \citep{austin2021structured,sahoo2024simple,shi2024simplified,nie2025large}, concatenated-score-based methods \citep{campbell2022continuous,sunscore,lou2024discrete,zhangtarget}, and flow-based methods \citep{campbell2024generative,gat2024discrete,vongeneralized}.

Our analysis uses transition rate matrices and the master equation. Therefore, our results apply directly to continuous-time flow-based approaches formulated in the same way. For transition-matrix-based and concatenated-score-based methods, the connections are more naturally described through their probability paths, learning objectives, and generation procedures. We explain these connections below and clarify which reformulations allow our analysis to be transferred to these related approaches.

Given a data distribution $P_1$ and an initial distribution $P_0$, we consider the following probability path:
\begin{equation*}
    P_t = \alpha(t) P_0 + \bigl(1-\alpha(t)\bigr) P_1 .
\end{equation*}
In transition-matrix-based methods, the forward noising path $p_t$ evolves from the data distribution $p_0$ under a rate matrix $H_t$:
\begin{equation*}
    p_t = p_0 + \int_0^t H_s p_s \, ds .
\end{equation*}
A common choice is $H_t=\beta(t)H$, where $H$ is a fixed rate matrix and $\beta(t)\ge 0$ controls the noising rate. For $H=\gamma(\pi\mathbf{1}^\top-I)$, where $\gamma>0$ is constant, $\pi$ is a probability column vector, and $\mathbf{1}$ is the all-ones column vector, the solution is
\begin{equation*}
    p_t = e^{-\bar{\Lambda}_t} p_0 + \left(1 - e^{-\bar{\Lambda}_t}\right) \pi ,
\end{equation*}
where $\bar{\Lambda}_t=\gamma\int_0^t\beta(s)\,ds$. If $\bar{\Lambda}_t\to\infty$ as $t\to\infty$, then $p_t\to\pi$. Hence, after appropriately identifying the endpoints and reparameterizing time, the forward marginals in transition-matrix-based methods have the same interpolation form as the probability path studied here. This relates the two formulations through their marginal probability paths.

Our learning objective is to estimate the coordinate-wise endpoint posteriors $P(X_1^i \mid \widetilde{X}_t)$, which determine the transition rates for single-coordinate jumps. Transition-matrix-based methods also commonly use similar objectives for endpoint prediction or denoising. In contrast, concatenated-score-based approaches often learn score ratios such as $P_t(y)/P_t(x)$. As shown in Proposition~1 of \cite{campbell2022continuous}, such objectives can be rewritten in denoising or posterior prediction form under suitable assumptions. Although expressed differently, these objectives can be embedded into a closely related estimation framework.

For generation, we use the transition rate matrix formulation in \eqref{master equation}, which is standard in continuous-time approaches \citep{campbell2022continuous,sunscore,gat2024discrete}. We also analyze the Euler discretization defined in \eqref{eq:euler}. This discretization converts the transition rate matrix into a transition probability matrix and yields a discrete-time sampling rule that matches the sampling mechanism of transition-matrix-based methods. Thus, the connection with transition-matrix-based methods also extends to the sampler.

In summary, the probability flow, learning objective, and generation procedure analyzed here are directly aligned with those of continuous-time flow-based methods and closely related to those of other mainstream discrete diffusion approaches. As a result, our conclusions apply directly to equivalent formulations of other discrete diffusion methods, or analogous results can be derived using the proof strategy developed here.

\section{Synthetic Experiments}
As discussed in Section~\ref{sec:connect with other methods}, the algorithm studied here is similar in implementation to existing discrete diffusion methods such as LLaDA~\citep{nie2025large}. We focus on synthetic datasets to examine the convergence behavior predicted by our theory, rather than evaluating large-scale generative performance on real datasets. Our goal is to study how the total variation distance between the generated distribution and the target distribution scales with the training sample size $n$.

We construct the target distribution $P_1$ from the following energy function:
\begin{equation*}
	E(x) = - \left( \sum_{i=1}^{d} \phi_{i}(x^i) + \sum_{1\le i<j\le d} \psi_{ij}(x^i,x^j) \right),\qquad x\in\mathcal V^d.
\end{equation*}
We draw the unary potentials $\phi_i(u)\sim N(0,1)$ for $1\le i\le d$ and $u\in\mathcal V$, and the pairwise potentials $\psi_{ij}(u,v)\sim N(0,\lambda^2)$ for $1\le i<j\le d$ and $u,v\in\mathcal V$. The parameter $\lambda$ controls the interaction strength. We set $\lambda=2$ in all experiments. The target distribution $P_1(x)$ is then defined by
\begin{equation*}
	P_1({x}) = \frac{\exp\big(-E({x})\big)}{\sum_{x'\in\mathcal V^d} \exp\big(-E({x}')\big)},\qquad x\in\mathcal V^d.
\end{equation*}

We consider two choices of $(S,d)$, namely $(S,d)\in \{(5,2),(10,3)\}$, and, for each setting, train the model with different sample sizes
\[
n\in \big\{50,100,200,1000,2000,4000,6000,8000,10000,20000\big\}.
\]
For each combination of $(S,d)$ and $n$, we repeat the experiment independently $20$ times to reduce the effect of random fluctuations. The model is trained using the empirical objective in \eqref{eq:sample level loss}, and samples are generated using the Euler scheme in \eqref{eq:euler}. In all experiments, we fix the terminal time at $T = 1 - 10^{-6}$ and the Euler step size at $h = 1/200$. Further reductions in the terminal gap $1-T$ or the step size $h$ produce no noticeable change in the measured TV distance. 

\begin{figure}[htbp!]
	\centering
	
	\begin{subfigure}[b]{0.48\textwidth}
		\centering
		\includegraphics[width=\textwidth]{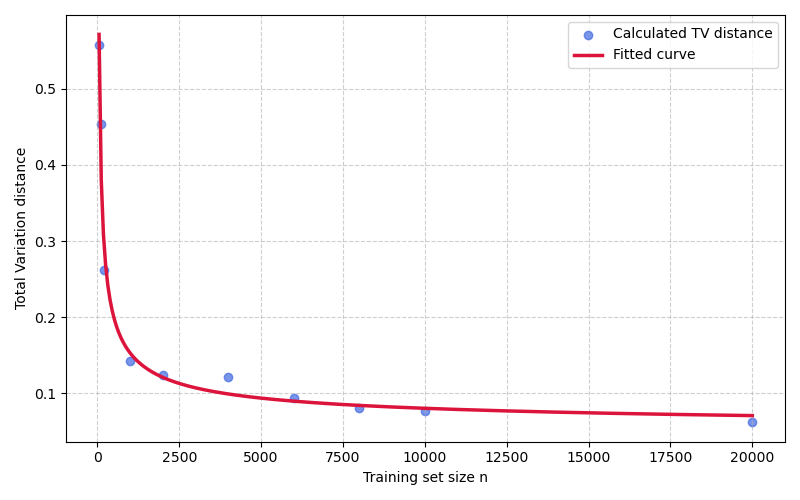}
		\caption{$(S,d) = (5,2)$}
		\label{fig:sub_left}
	\end{subfigure}
	\hfill 
	\begin{subfigure}[b]{0.48\textwidth}
		\centering
		\includegraphics[width=\textwidth]{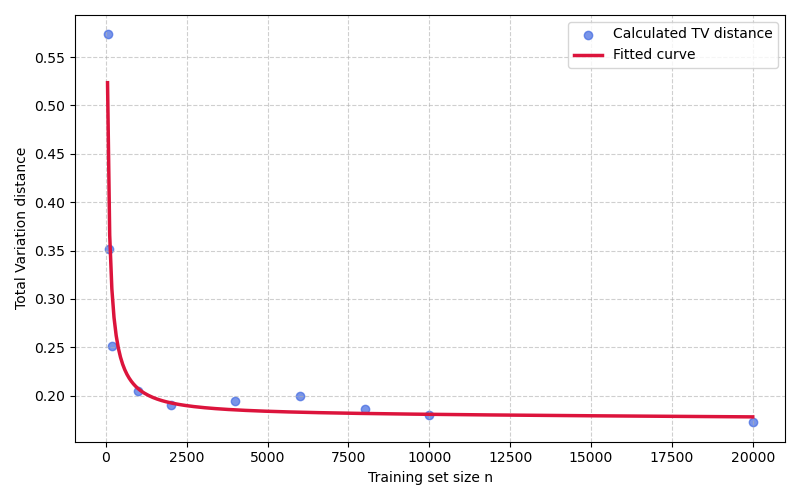}
		\caption{$(S,d) = (10,3)$}
		\label{fig:sub_right}
	\end{subfigure}
	
	\caption{Total variation distance between the generated distribution and the target distribution versus the training sample size $n$ for two choices of $(S,d)$. The blue markers show the mean TV distances over the $20$ independent runs, and the red curve shows the fitted reference curve.}
	\label{fig:simulation}
\end{figure}

For each trained model, we form an empirical output distribution from $200{,}000$ generated samples and compute its TV distance from the target distribution $P_1$. We then plot the TV distances averaged over the $20$ independent runs against the training sample size $n$ and compare them with the reference curve
\[
\frac{a\log^{11/2}(n)}{\sqrt{n}}+\frac{b}{\sqrt{n}},
\]
where $a$ and $b$ are fitted constants used for visual comparison. Figure~\ref{fig:simulation} reports the results. In both settings, the total variation distance decreases as $n$ increases, and the observed trend is consistent with the theoretical convergence rate.

\section{Conclusion}
We use the master equation to connect posterior estimation to generation error in discrete diffusion models. In the continuous-time flow studied here, exact coordinate-wise posteriors conditioned on the full state reproduce the prescribed interpolation path $Q_t$, so the population factorization error vanishes. This path converges to the joint target distribution even when the data coordinates are dependent. By exploiting the finiteness of the state space, we obtain a non-asymptotic bound on the expected total variation distance between the target distribution and the distribution generated by the Euler scheme. For fixed vocabulary size and sequence length, the bound is of order $n^{-1/2}$ up to logarithmic factors. The framework also clarifies the connections to several existing discrete diffusion methods. In both synthetic settings, the observed decay of total variation error with sample size is consistent with the theoretical convergence rate.

Both the error bound and the network construction depend on $S^d$, the number of states. An interesting open question is whether structural properties of the target distribution can be exploited to alleviate this dependence while preserving the near-parametric convergence rate in $n$. Another promising direction is to establish the approximation and complexity bounds necessary to extend the present analysis to Transformer-based posterior predictors.

\vskip 0.2in
\bibliography{reference}	

\end{document}